\documentclass[letterpaper, 10 pt, conference]{ieeeconf}
\IEEEoverridecommandlockouts
\usepackage[T1]{fontenc}
\usepackage{newtxtext,newtxmath}
\usepackage{graphicx,booktabs,amsmath,cite,url,xcolor,multirow}
\usepackage[hidelinks]{hyperref}
\newcommand{\etal}{\emph{et~al.}}
\newcommand{\NeeFastest}{0.95}
\newcommand{\NeeFine}{1.81}

\newcommand{\NfmMcol}{201}

\newcommand{\NoursFastT}{0.42}

\newcommand{\NGlMOne}{94.4}

\newcommand{\NGlMTot}{331}
\newcommand{\NGlTOne}{81.8}

\newcommand{\NGlTFive}{86.8}

\newcommand{\NGlKOne}{76.2}

\newcommand{\NVgMOne}{3.8}

\newcommand{\NVrEOne}{81.2}

\newcommand{\NVrETot}{9.50}

\newcommand{\NFiMOne}{90.9}

\newcommand{\NFiMTot}{0.63}
\newcommand{\NFiTOne}{85.7}

\newcommand{\NFiTFive}{95.1}

\newcommand{\NFiKOne}{82.3}

\newcommand{\NFiEOne}{80.7}

\newcommand{\NFiEMiss}{2.0}
\newcommand{\NFiETot}{0.28}

\newcommand{\NGlChurchOne}{64.4}

\newcommand{\NGlCourthouseOne}{93.9}

\newcommand{\NGlPalaceOne}{36.2}

\newcommand{\NGlBallroomOne}{20.4}

\newcommand{\NVrTruckOne}{39.9}

\newcommand{\NVrTrainOne}{9.0}

\newcommand{\NVrUndTrainOne}{90.2}

\newcommand{\NVrUndTruckOne}{89.3}

\newcommand{\NFiLondonLost}{126}

\newcommand{\NFiChurchOne}{69.2}

\newcommand{\NFiCourthouseOne}{76.4}

\newcommand{\NFiPalaceOne}{57.7}

\newcommand{\NFiBallroomOne}{83.4}

\newcommand{\NGlWins}{15}
\newcommand{\NIsWins}{9}
\newcommand{\NGlTSol}{405}

\newcommand{\NIsTSol}{328}

\newcommand{\NFiTSol}{1.10}
\newcommand{\NratioMin}{60}
\newcommand{\NratioMax}{780}
\newcommand{\NsameTrain}{27.04}
\newcommand{\NrefTrain}{27.18}

\newif\ifweb \webtrue

\title{\LARGE \bf Subsecond Structure from Motion:\\From Photos to Trained Gaussians in About One Second}
\author{\authorblockN{Hao Xuan Zhang}
\authorblockA{\textit{The University of British Columbia}\\
\textit{Columbia University}\\
zhangzhx@student.ubc.ca}
\and
\authorblockN{Zhengbo Zou}
\authorblockA{\textit{Columbia University}\\
zhengbo.zou@columbia.edu}}
\makeatletter
\let\titleonly\@maketitle
\renewcommand{\@maketitle}{\titleonly
\vspace{1.5ex}\begin{center}\def\@captype{figure}\setcounter{figure}{0}%
\includegraphics[width=\textwidth]{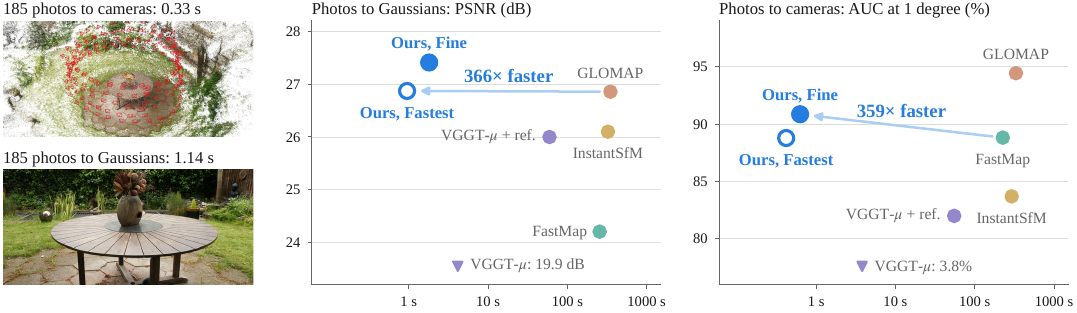}
\caption{Left: the scene \emph{garden}. Middle and right: quality against time (logarithmic) on an RTX~4090, measured from the photo files on. PSNR: mean of 13 scenes, all trained with InstantGS. AUC: mean of the nine scenes of Mip-NeRF~360. VGGT-$\mu$ without refinement lies below the range shown.}
\label{fig:teaser}
\end{center}}
\makeatother
\begin{document}
\maketitle
\thispagestyle{empty}
\pagestyle{empty}
\begin{abstract}
Training a 3D Gaussian Splatting model now takes less than a second, but computing the camera poses it needs still takes minutes. We present a structure-from-motion system in which almost all computation, from decoding the photos to bundle adjustment, runs in large batches on one GPU. It uses classical components and no learned ones: SIFT, pair selection by votes of coarse features, the 5-point algorithm, rotation averaging, convex position estimation and dense Schur-complement bundle adjustment. On the nine scenes of Mip-NeRF~360 it computes the poses from the photo files in \NoursFastT{}~s on average on an RTX~4090. Combined with InstantGS, it turns photo files into a trained model in \NeeFastest{}~s on average over 13 standard scenes, or in \NeeFine{}~s with a setting that gives higher quality. This is much faster than existing methods. Code: \textcolor{blue}{\url{https://github.com/harryzhangzhx/FlashSfM}}
\end{abstract}

\section{INTRODUCTION}
3D Gaussian Splatting (3DGS)~\cite{gs3d} turns a set of photos into a model that can be rendered in real time, which makes it attractive for mapping, simulation and teleoperation in robotics. Its training time has dropped from tens of minutes to below one second~\cite{instantgs}. All of these numbers start from known camera poses. The poses usually come from structure from motion (SfM), and with the common tools this step takes minutes to hours for a few hundred photos. The time between taking the photos and having the model is therefore now almost entirely the time of SfM. Most of it goes into extracting and matching features, so a faster solver alone is not enough.

This paper describes an SfM system in which almost all computation runs on one consumer GPU and is formulated as a small number of large parallel operations. The components are classical: SIFT features, preemptive pair selection, the 5-point algorithm, rotation averaging, convex position estimation and bundle adjustment. There is no learned component. On the nine Mip-NeRF~360 scenes the system needs \NoursFastT{}~s on average from JPEG files to camera poses on an RTX~4090. Connected to InstantGS~\cite{instantgs} in the same process, it yields a trained Gaussian model \NeeFastest{}~s after reading the first file, averaged over the 13 scenes that are commonly used for view synthesis (Fig.~\ref{fig:teaser}).

Our contributions are:
\begin{itemize}
\item a GPU formulation of the complete SfM pipeline, from JPEG files to refined poses, whose cost for a few hundred photos is a fraction of a second;
\item a coupling with Gaussian training that avoids files, starts from verified dense points and thereby shortens training;
\item an evaluation against four recent systems on \ifweb 65 scenes with 7 to 2915 photos\else 63 scenes with 7 to 1920 photos\fi, on the same machine and with two fixed settings, in which we time everything from the photo files on. It includes the cases in which our system is less accurate than others or fails.
\end{itemize}

\section{RELATED WORK}
\textbf{Structure from motion.} Incremental SfM, with COLMAP~\cite{colmap} as the most widely used implementation, registers photos one after the other with repeated bundle adjustment. Global SfM estimates all rotations~\cite{l1irls} and then all positions~\cite{lud,onedsfm} at once; GLOMAP~\cite{glomap} showed that this can match the accuracy of COLMAP at a fraction of its cost by solving for positions and points jointly.

\textbf{SfM on GPUs.} Wu~\cite{wu} combined GPU features, preemptive matching and efficient bundle adjustment. Recent work moves the mapping stage to the GPU. Zhan \etal~\cite{bae} implement sparse second-order optimization in PyTorch, and InstantSfM~\cite{instantsfm} builds a global SfM system on it. FastMap~\cite{fastmap} replaces second-order bundle adjustment with first-order optimization whose cost per step does not depend on the number of matches. CuSfM~\cite{cusfm} targets robot trajectories with known approximate poses. InstantSfM and FastMap start from a database of features and matches that COLMAP has computed, and that time is usually reported separately or not at all. We measure from the photo files.

\textbf{Feed-forward reconstruction.} VGGT~\cite{vggt} and its successors predict cameras with a transformer. VGGT-$\mu$~\cite{vggtmu} regresses relative poses with a small network and handles a thousand frames in seconds; an optional refinement matches learned features~\cite{loma} and alternates triangulation and bundle adjustment~\cite{keystone}. LoopMap~\cite{loopmap} iterates a feed-forward model. We compare with VGGT-$\mu$ with and without refinement.

\textbf{Fast Gaussian Splatting.} The original optimization of 3DGS~\cite{gs3d} takes tens of minutes. FastGS~\cite{fastgs} and SprintGS~\cite{sprintgs} remove redundant computation, EDGS~\cite{edgs} replaces densification by dense initialization, and InstantGS~\cite{instantgs} redesigns algorithm and GPU execution to train in under one second. All of them assume that camera poses are given. On-the-fly NVS~\cite{onthefly} estimates poses and Gaussians jointly while photos arrive. We keep pose estimation and training separate and make the former as fast as the latter.

\section{METHOD}
\label{sec:method}

The input is a folder of $N$ photos. The output is one rotation $R_i$, center $c_i$ and set of intrinsics per photo, a sparse point cloud and, if requested, a trained Gaussian model. The steps are those of a standard global SfM pipeline~\cite{glomap}. The contribution is in how each step is formulated so that it runs as a few large GPU launches whose results stay on the GPU. Two principles are used throughout: (i)~work is batched over all photos or all photo pairs, so that no step loops over them on the host; (ii)~whenever a linear system is small enough to be dense, it is solved densely, because a dense Cholesky factorization of a few thousand unknowns takes milliseconds on a GPU.

\subsection{Features}
SIFT~\cite{sift} is computed for 16 photos at a time. A single kernel launch per octave computes the six Gaussian levels of all 16 photos, working on $32\times32$ pixel tiles held in on-chip memory; the next octave is subsampled from the current one. We use three scales per octave and do not upsample the input. Instead of sorting candidates by response, a histogram over scale gives, per photo, the threshold that keeps the $K$ \emph{coarsest} keypoints. Coarse keypoints are the most repeatable under change of scale and viewpoint~\cite{wu}, and storing them in order of decreasing scale lets later steps use a prefix of the list. Descriptors use the RootSIFT normalization~\cite{rootsift} and are stored as half-precision vectors of unit length.

\subsection{Pair Selection and Matching}
\label{sec:match}
Matching all pairs exhaustively dominates the total time of the usual pipeline (Sec.~\ref{sec:time}). We follow the preemptive matching idea of Wu~\cite{wu}: the 512 coarsest features of every photo are compared for \emph{all} pairs of photos, which is one large half-precision matrix product computed in tiles, and the matches that pass the ratio test are counted. Each photo is then connected to its $k=24$ partners with the most votes, provided that there are at least six. This replaces retrieval with learned descriptors and needs no vocabulary.

For small sets, matching everything is affordable: with at most 1000 pairs of photos (45 photos), all pairs are matched with at least 4096 features, and with at most 500 pairs (32 photos) with 8192.

The selected pairs are matched with the first $K_m$ features, again by batched matrix products. A custom reduction finds the two largest similarities of each row. As descriptors are non-negative, similarities can be compared as integers, and similarity and column index are packed into one 32-bit word. A ratio test (0.8) and a one-to-one constraint follow.

\subsection{Focal Length and Two-View Geometry}
\label{sec:twoview}
Relative poses are estimated with the 5-point algorithm~\cite{nister}, one thread block per pair. Each of the 128 threads solves two minimal samples, i.e.\ 256 hypotheses per pair, and scores them by the truncated squared Sampson error on at most 256 matches with a threshold of 2~px. The best hypothesis is refined by 12 robust Gauss--Newton steps over the five degrees of freedom using all matches.

If the focal length is unknown, the same kernel determines it. All combinations of 28 candidate focal lengths and 128 well-matched pairs are evaluated in one launch, and the candidate with the highest summed inlier score is kept and refined on a finer grid. This one-dimensional search replaces view-graph calibration and needs no initial guess. For raw photos, lens distortion shifts the optimum: on \emph{Playground}, the search without distortion returned a focal length 28\,\% too long. We therefore search over the focal length and six values of the radial term together. If the coarse bundle adjustment of Sec.~\ref{sec:ba} later changes the focal length by more than 5\,\%, the relative poses were estimated with a wrong camera, and the steps from here on are repeated with the new value.

\subsection{Global Rotations and Positions}
\label{sec:rot}
Rotations are initialized along a maximum spanning tree and refined by iteratively reweighted least squares, first with $\ell_1$ and then with Geman--McClure weights~\cite{l1irls}. We write the residual of pair $(i,j)$ in the world frame, $r_{ij}=\log(R_j^\top R_{ij}R_i)$, so that each step solves one scalar-weighted graph Laplacian of size $N$ with three right-hand sides instead of a system of size $3N$. At this size a dense Cholesky factorization takes a few milliseconds; it runs on the CPU for up to 400 photos and on the GPU beyond. Only pairs with at least 20 inliers that make up more than a quarter of their matches are used. Pairs that disagree with the result by more than $5^\circ$ are removed and the step is repeated. Photos outside the largest connected component, and photos with fewer than 15 observations after bundle adjustment, are left out of the result.

Verified matches are linked into tracks by lock-free union--find on the GPU. For the camera positions we use the convex least-unsquared-deviations formulation~\cite{lud},
\begin{equation}
\min_{c,\;s_{ij}\ge 1}\;\sum_{(i,j)} w_{ij}\,\bigl\| c_i-c_j-s_{ij}\,v_{ij}\bigr\|,\qquad v_{ij}=R_j^\top t_{ij},
\label{eq:lud}
\end{equation}
where $t_{ij}$ is the relative translation direction and $w_{ij}$ grows with the number of inliers and the triangulation angle. It is solved by 16 reweighted steps, each a dense Cholesky factorization of size $3N$. It involves no points and needs no random initialization, in contrast to the joint positioning of cameras and points in~\cite{glomap}.

Directions alone determine the relative size of loosely connected groups of photos poorly. Features that were matched in several pairs contain this information: a feature has one depth in its photo, so its depths triangulated from two pairs, each with a baseline of unit length, give the ratio of the two baselines. With $x_e$ the logarithm of the baseline of pair $e$, $z_{en}$ the depth of feature $n$ triangulated from pair $e$, and $D_n$ the logarithm of its true depth, we solve
\begin{equation}
\min_{x,\,D}\;\sum_{(e,n)} \omega_{en}\,\bigl| x_e+\log z_{en}-D_n\bigr|
\label{eq:ratio}
\end{equation}
by two reweighted steps. $D$ is eliminated, and the system in $x$ is solved by ten conjugate gradient steps with a two-level preconditioner whose coarse level has one unknown scale per photo. The positions then follow from the directions and the now known lengths by reweighted least squares.

\subsection{Loosely Connected Scenes}
\label{sec:loose}
Selecting pairs by votes can miss most of the overlap between two parts of a scene. We detect this from the graph of verified pairs. If the second smallest eigenvalue of its normalized Laplacian is below 0.005, the scene is close to falling apart, and three additional steps are taken; on all other scenes they are skipped. The eigenvalue is obtained by squaring a dense matrix ten times, which takes 1 to 4~ms.

\emph{Matching around weak links.} A verified pair is weak if fewer than 15 other paths of two or three verified pairs connect its photos. Photos that are neighbors of its two ends probably see the same place, so such pairs are matched as well, with 4096 (\emph{Fastest}) or 8192 (\emph{Fine}) features. This follows the idea of query expansion~\cite{rome}. It is repeated, with at most $2N$ new pairs per round, until hardly any pass verification.

\emph{Unbiased sample.} Pairs chosen for their similarity favor sides of a building that look alike. If at least $N/10$ verified pairs contradict the averaged rotations but agree with each other in triangles, $4N$ random pairs between the parts in question are matched, and the rotations are averaged again.

\emph{Two layouts.} The first round of bundle adjustment is run from the positions with and without the baseline ratios of Eq.~\ref{eq:ratio}. The second is used only if its cost is at least 10\,\% lower.

\subsection{Bundle Adjustment}
\label{sec:ba}
We minimize the reprojection error under a Cauchy loss with Levenberg--Marquardt steps. One kernel evaluates residuals and derivatives, eliminates each point and adds its contribution to the reduced camera system $S$ of size $6N+c$, where $c$ is the number of shared intrinsic parameters. The usual scatter of a track with $n$ observations writes $\mathcal{O}(n^2)$ blocks, which causes heavy contention for long tracks. For tracks with more than ten observations we therefore write their factor into a dense matrix $Z$ and subtract $ZZ^\top$ by one matrix product. $S$ is factorized densely in single precision.

The optimization goes from coarse to fine. It starts from the tracks that are among the 100 longest of any photo, with loss scales of 32, 8 and 2~px. In the first two rounds the rotations are kept, as they are more accurate than the positions at this point. All tracks with at least three observations are then triangulated, filtered (reprojection error, and triangulation angle above $1^\circ$) and optimized at 2~px and 1~px.

\textbf{Camera models.} All photos of a set share one camera unless stated otherwise. For photos that were undistorted beforehand we estimate the focal length and the pixel aspect ratio, for raw photos the focal length and one radial distortion term. The principal point is assumed to be in the image center; optionally, its offset is estimated in the last bundle adjustment.

\ifweb \textbf{Photo collections.} For internet photos, every photo has its own focal length and distortion term, with weak priors. Metadata focal lengths are used if present, otherwise the search of Sec.~\ref{sec:twoview} is run per photo against its neighbors. $k$ is raised to 50, and the thresholds of Sec.~\ref{sec:rot} to 30 inliers and $8^\circ$.

\fi\subsection{From Cameras to Gaussians}
\label{sec:gs}
Training uses InstantGS~\cite{instantgs}, called in the same process. Three things make the combination faster than running the two programs in sequence.

\emph{No detour through files.} JPEG files are decoded on the GPU. The decoded photos, which SfM reads as grayscale, are the training images; poses and points are passed as tensors.

\emph{Dense starting points.} Following the observation of EDGS~\cite{edgs} that well-placed initial Gaussians reduce the need for densification, we start from about $10^5$ additional points. We draw pixels from a low-discrepancy sequence in every training photo, take a depth interval from the eight nearest SfM points, and search this interval by normalized cross-correlation of $7\times7$ patches against the four best neighboring photos. Pixels whose two best views agree (mean correlation above 0.75) are kept. This is plain patch matching without a learned matcher.

\emph{Shorter schedule.} Starting closer to the solution allows the 1000-step schedule of InstantGS to be compressed uniformly to 650 steps. Conversely, a schedule of 1500 steps gives higher quality.

\subsection{Two Fixed Settings}
All experiments use one of two settings, chosen once and kept for every scene and dataset: \emph{Fastest} ($K_m=2048$, 650 training steps) and \emph{Fine} ($K_m=4096$, 1500 training steps), both with $K=8192$. The small and the loosely connected scenes are recognized by the rules given above, which are the same for every dataset.

The SfM code consists of about 2200 lines of C++ and CUDA and 1700 lines of Python. CUDA kernels are called through a C interface; PyTorch is used for memory management, matrix products and Cholesky factorization.

\section{EXPERIMENTS}
\label{sec:exp}
\subsection{Setup}
\label{sec:setup}
\textbf{Data.} Pose accuracy is measured on Mip-NeRF~360~\cite{m360} (9 scenes, 125--311 photos), Tanks and Temples~\cite{tnt} (21 scenes, 151--1106 photos), and ETH3D~\cite{eth3d} (25 scenes, 7--110 photos). Six larger scenes with 990 to 1920 photos come from Zip-NeRF~\cite{zipnerf} and Mill-19~\cite{mill}.\ifweb{} Two internet collections of 1DSfM~\cite{onedsfm} with 1344 and 2915 photos serve to compare run times.\fi{} View synthesis is measured on the 13 scenes used by most work on 3DGS: Mip-NeRF~360, two scenes of Tanks and Temples and two of Deep Blending~\cite{db}. For Tanks and Temples, Zip-NeRF and Mill-19 we use the photos, reference poses and COLMAP databases published by the authors of FastMap~\cite{fastmap}. The reference poses of ETH3D were obtained with the help of laser scans, those of the other sets with SfM software. Differences well below $1^\circ$ on these sets should therefore not be over-interpreted.

\textbf{Image sizes.} All methods get the same files. For Mip-NeRF~360 these are the reduced photos commonly used for training (about 1240 to 1560 pixels wide), for view synthesis on Tanks and Temples and Deep Blending they are 980 to 1330 pixels wide, and for pose accuracy on Tanks and Temples 1920 to 2048. The photos of ETH3D were reduced to 3200 pixels beforehand\ifweb, those of the internet collections to at most 1600\fi; this is not part of any time. Our program decodes photos with 4000 or more pixels at half size, which concerns \emph{Berlin}, \emph{Building} and \emph{Rubble}, and VGGT-$\mu$ reduces all photos to 256 pixels by default.

\textbf{Methods.} We compare with GLOMAP~\cite{glomap} (the version contained in COLMAP~4.2), InstantSfM~\cite{instantsfm}, FastMap~\cite{fastmap} and VGGT-$\mu$~\cite{vggtmu} with and without its refinement, all with released code and default settings, apart from the camera model and the intrinsics, which are set to suit each dataset. The first three start from the same database of up to 8192 SIFT keypoints per photo, the default of COLMAP (a keypoint with two dominant orientations gives two features), and exhaustive matches, computed with COLMAP on the GPU\ifweb{} (fewer for the internet collections, Sec.~\ref{sec:web})\fi{}. If the intrinsics are unknown, focal lengths are first estimated with the view-graph calibration of COLMAP for both GLOMAP and InstantSfM, and this time is included; the calibration built into InstantSfM failed on several scenes. Exhaustive matching is our choice; for larger sets, the documentation of COLMAP recommends matching fewer pairs, which would shorten the total times of these methods. On ETH3D we evaluate with known and with unknown intrinsics, and as the principal point of these photos is clearly off-center, GLOMAP and our method refine it in the unknown case. VGGT-$\mu$ has no input for known intrinsics and no model of lens distortion.

\textbf{Hardware.} All programs ran on the same desktop with an RTX~4090 (24~GB), an 8-core Ryzen~7~5800X and 32~GB of RAM. We use the default conda-forge package of COLMAP, in which the global positioning and bundle adjustment of GLOMAP run on the CPU. A custom build with the GPU solver cuDSS would shorten the solver time, but the improvement in total time is limited: on Mip-NeRF~360, 223 of the 331~s are spent outside positioning, bundle adjustment and the final refinement.

\textbf{Metrics.} For all pairs of photos we take the larger of the error in relative rotation and in the direction of relative translation, and report the area under the cumulative error curve (AUC) up to $1^\circ$, $3^\circ$ and $5^\circ$. Pairs with an unregistered photo count as failures. We report two times. \emph{Solver} is the time that a program reports for itself: for the methods starting from a database it excludes features and matching, for VGGT-$\mu$ and for ours it covers everything after the photos are in memory. \emph{Total} runs from photo files to poses. The difference between the two is feature extraction and matching for the methods starting from a database, and only reading the photos for VGGT-$\mu$ and for ours. The solver times of the two groups therefore cover different work, and only the total times are directly comparable. The refinement of VGGT-$\mu$ reads the photos while matching, so only its total time is known. Start-up of the programs is excluded for all methods. Our times are taken in a running process after an untimed warm-up run on the same scene: the CUDA context exists, the kernels are loaded, memory buffers of the right size are allocated, and the operating system holds the photo files in memory. The first run on a new scene in a running process is slower; from photo files to the trained model with \emph{Fastest} it took 0.1 to 0.3~s longer on three scenes (\emph{garden}, \emph{kitchen}, \emph{playroom}), and 0.5~s longer as the very first run of a process, not counting the start of Python. Our accuracies are the mean and our times the median of five runs per scene. Three runs were made with GLOMAP on ETH3D and with FastMap and InstantSfM on ETH3D and the view synthesis scenes, except FastMap on \emph{door} with known intrinsics; all other results of the compared methods are single runs. Our method and its thresholds were developed on the same datasets that are used here, including difficult scenes of Tanks and Temples and the large scenes; there is no separate set of scenes that we did not look at. The two settings are the same for all scenes.

\subsection{Camera Poses}
\begin{table*}[t]
\caption{Pose accuracy (AUC, \%) and time (s). Solver: without features and matching for GLOMAP, FastMap and InstantSfM, with them for ours; total: from photo files to poses; n/a: not applicable or not known separately (Sec.~\ref{sec:setup})}
\label{tab:sfm}
\centering\footnotesize\setlength{\tabcolsep}{2.6pt}
\begin{tabular}{lrrrrrrrrrrrrrrrrrrrr}
\toprule
& \multicolumn{5}{c}{Mip-NeRF 360 (9 scenes)} & \multicolumn{5}{c}{Tanks and Temples (21)} & \multicolumn{5}{c}{ETH3D, known (25)} & \multicolumn{5}{c}{ETH3D, unknown (25)}\\
\cmidrule(lr){2-6}\cmidrule(lr){7-11}\cmidrule(lr){12-16}\cmidrule(lr){17-21}
& $1^\circ$ & $3^\circ$ & $5^\circ$ & solver & total & $1^\circ$ & $3^\circ$ & $5^\circ$ & solver & total & $1^\circ$ & $3^\circ$ & $5^\circ$ & solver & total & $1^\circ$ & $3^\circ$ & $5^\circ$ & solver & total\\
\midrule
GLOMAP~\cite{glomap} & \textbf{94.4} & \textbf{98.1} & \textbf{98.9} & 130 & 331 & 81.8 & 85.8 & 86.8 & 405 & n/a & 76.2 & 84.1 & 85.9 & 8.71 & 17.2 & 69.5 & 78.9 & 81.3 & 17.3 & 30.4 \\
FastMap~\cite{fastmap} & 88.8 & 96.2 & 97.7 & 24.3 & 226 & 52.7 & 72.5 & 78.7 & 41.0 & n/a & 53.2 & 64.4 & 68.5 & 18.2 & 26.9 & 39.1 & 58.8 & 65.4 & 19.6 & 32.8 \\
InstantSfM~\cite{instantsfm} & 83.7 & 90.9 & 92.4 & 91.1 & 292 & 72.7 & 80.4 & 82.2 & 328 & n/a & 72.3 & 82.2 & 85.0 & 21.1 & 29.5 & 34.6 & 50.2 & 54.8 & 23.5 & 36.6 \\
VGGT-$\mu$~\cite{vggtmu} & 3.8 & 34.9 & 55.4 & 0.52 & 3.80 & 12.3 & 49.1 & 63.9 & 1.01 & 8.13 & n/a & n/a & n/a & n/a & n/a & 8.7 & 33.8 & 48.0 & \textbf{0.06} & 2.25 \\
VGGT-$\mu$ + refinement & 82.0 & 91.0 & 94.6 & n/a & 55.1 & 11.2 & 41.6 & 56.2 & n/a & 83.8 & n/a & n/a & n/a & n/a & n/a & \textbf{81.2} & \textbf{92.2} & \textbf{94.8} & n/a & 9.50 \\
\midrule Ours, Fastest & 88.8 & 96.2 & 97.7 & \textbf{0.28} & \textbf{0.42} & 83.4 & 92.6 & 94.6 & \textbf{0.65} & \textbf{0.89} & 82.1 & 91.2 & 93.3 & \textbf{0.16} & \textbf{0.25} & 80.3 & 90.4 & 92.7 & 0.18 & \textbf{0.26} \\
Ours, Fine & 90.9 & 96.9 & 98.1 & 0.49 & 0.63 & \textbf{85.7} & \textbf{93.4} & \textbf{95.1} & 1.10 & 1.34 & \textbf{82.3} & \textbf{91.4} & \textbf{93.4} & 0.18 & 0.26 & 80.7 & 90.7 & 93.0 & 0.19 & 0.28 \\ 
\bottomrule
\end{tabular}
\end{table*}
Table~\ref{tab:sfm} lists accuracy and time. No method is the most accurate on all datasets.

\emph{Mip-NeRF~360.} GLOMAP is the most accurate method, with \NGlMOne{}\,\% at $1^\circ$ against \NFiMOne{}\,\% for \emph{Fine}, and it is ahead of us on every one of the nine scenes. The gap narrows to less than one point at $5^\circ$. \emph{Fastest} is on par with FastMap. InstantSfM is within three points of GLOMAP on five scenes, but fails on \emph{kitchen}, which lowers its mean. GLOMAP needs \NGlMTot{}~s per scene including features and matching, \emph{Fine} \NFiMTot{}~s.

\emph{ETH3D.} These scenes have few photos with wide baselines, and their reference does not come from COLMAP. With known intrinsics, \emph{Fine} has the highest mean (\NFiKOne{}\,\% at $1^\circ$, GLOMAP \NGlKOne{}\,\%). The difference stems from a few scenes, above all \emph{exhibition hall}, \emph{old computer} and \emph{bridge}, of which GLOMAP places many photos wrongly. Our system is clearly behind on \emph{electro} and \emph{lounge}. On \emph{lounge} (10 photos) it leaves out four photos, and no method exceeds 47\,\% at $5^\circ$. On most of the other scenes the two are within a few points. With unknown intrinsics, VGGT-$\mu$ with refinement is the most accurate method at all thresholds, by a small margin (\NVrEOne{}\,\% at $1^\circ$, \emph{Fine} \NFiEOne{}\,\%). It registers all photos, whereas our settings leave out \NFiEMiss{}\,\%, most of them in \emph{lounge}, where only VGGT-$\mu$ finds the overall layout. It takes \NVrETot{}~s per scene, \emph{Fine} \NFiETot{}~s. FastMap and InstantSfM lose much of their accuracy when the intrinsics are unknown. One FastMap run (\emph{door}, 7 photos, known intrinsics) took 6437~s; we left it out of the mean times.

\emph{Tanks and Temples.} \emph{Fine} has the highest average at $1^\circ$ (\NFiTOne{}\,\%, GLOMAP \NGlTOne{}\,\%) and at $5^\circ$ (\NFiTFive{}\,\%, GLOMAP \NGlTFive{}\,\%). The averages hide two different behaviors. GLOMAP is more precise than \emph{Fine} at $1^\circ$ on \NGlWins{} of the 21 scenes, but on \emph{Truck} and \emph{Caterpillar} it places groups of photos wrongly and gets only about half of the pairs right, and on \emph{Ballroom} it reaches \NGlBallroomOne{}\,\% (\emph{Fine} \NFiBallroomOne{}\,\%). InstantSfM is more precise than \emph{Fine} on \NIsWins{} scenes, but fails on \emph{Truck} and \emph{Ballroom} and runs out of GPU memory on \emph{Courthouse} in two of two attempts. Our weakest scenes are large buildings: \emph{Palace} (\NFiPalaceOne{}\,\% at $1^\circ$, GLOMAP \NGlPalaceOne{}\,\%), \emph{Church} (\NFiChurchOne{}\,\%, GLOMAP \NGlChurchOne{}\,\%) and \emph{Courthouse}, where GLOMAP is much better (\NFiCourthouseOne{}\,\% and \NGlCourthouseOne{}\,\%). In \emph{Palace}, a group of 43 photos is attached at a similar-looking place. The photos of Tanks and Temples have lens distortion, which VGGT-$\mu$ does not model. This explains its low accuracy here: on \emph{Train} and \emph{Truck} the refined version reaches \NVrTrainOne{}\,\% and \NVrTruckOne{}\,\%, but \NVrUndTrainOne{}\,\% and \NVrUndTruckOne{}\,\% on the undistorted photos of the same scenes that are used for view synthesis. On \emph{Courthouse} it runs out of memory. Failed scenes count as 0\,\% in the averages. The solver of GLOMAP takes \NGlTSol{}~s and that of InstantSfM \NIsTSol{}~s per scene, \emph{Fine} takes \NFiTSol{}~s including features and matching. As the databases were provided by others, no total time can be given for the methods that start from them.

\begin{figure}[t]
\centering\includegraphics[width=\linewidth]{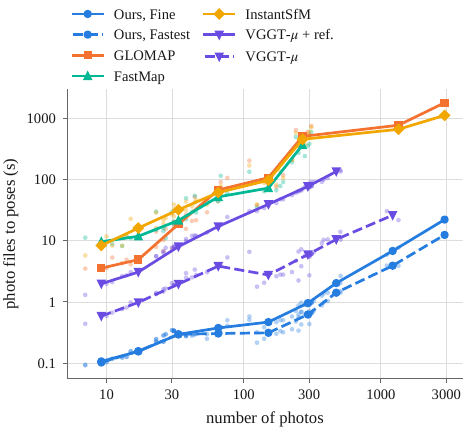}
\caption{Time from photo files to poses against the number of photos. Dots are scenes, lines connect medians of groups of similar size. Scenes with databases provided by others are missing for the methods that need them. The two largest sets are matched to 100 photos each instead of exhaustively.}
\label{fig:time}
\end{figure}
\emph{Time.} Fig.~\ref{fig:time} shows the total time of all scenes. On Mip-NeRF~360 and ETH3D, our settings are \NratioMin{} to \NratioMax{} times faster on average than the three methods that start from a database. Most of this factor comes from computing the features and matches: on Mip-NeRF~360 these alone take \NfmMcol{}~s. The solvers of these methods differ from ours by a smaller, but still large, factor. VGGT-$\mu$ without refinement is the fastest alternative; its poses are much coarser, with \NVgMOne{}\,\% at $1^\circ$ on Mip-NeRF~360.

\begin{figure*}[t]
\centering\includegraphics[width=\linewidth]{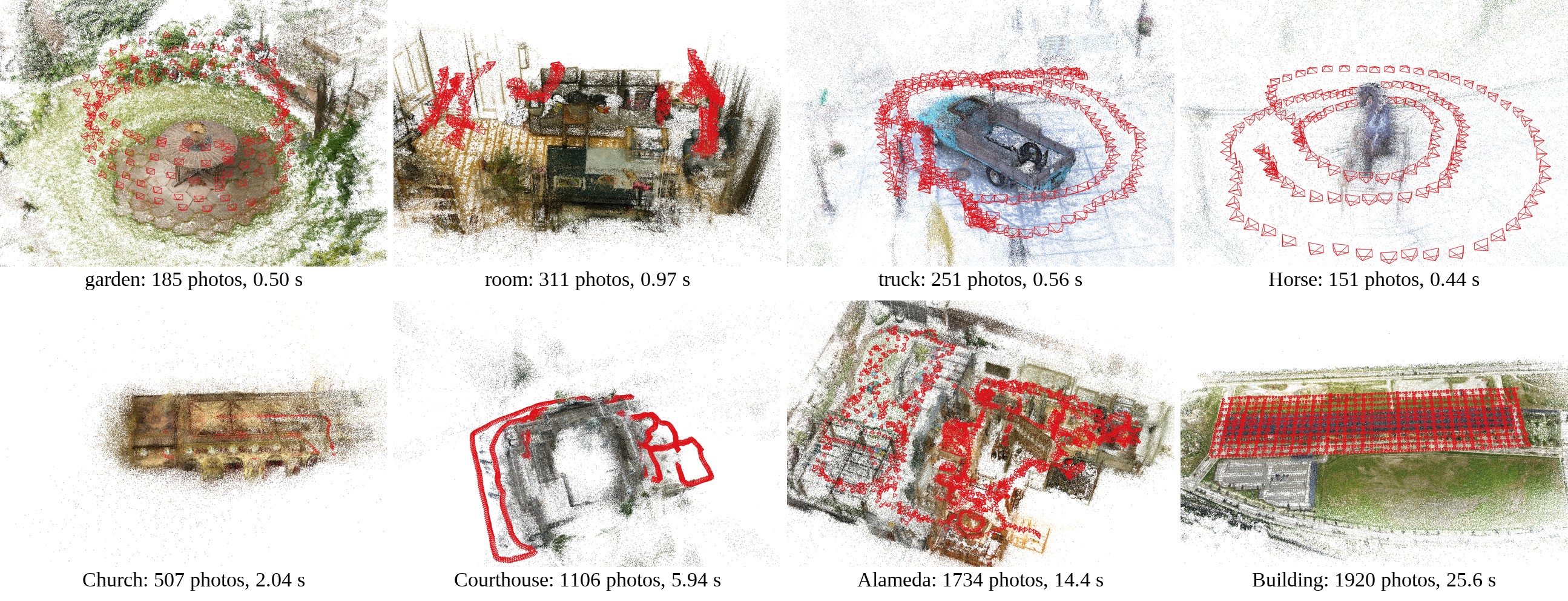}
\caption{Reconstructions with the setting \emph{Fine}: points and estimated cameras (red), with the number of photos and the time from photo files to poses (median of five runs). These times include reading the photos and are therefore longer than the solver times in Table~\ref{tab:large}. \emph{Alameda} is a scene of Zip-NeRF~\cite{zipnerf}, \emph{Building} of Mill-19~\cite{mill}.}
\label{fig:cameras}
\end{figure*}
Fig.~\ref{fig:cameras} shows some of the reconstructions.

\subsection{Large Scenes}
\label{sec:large}
\begin{table*}[t]
\caption{Large scenes: pose accuracy (AUC, \%) and solver time (s). mem.: GPU memory (24~GB) exceeded. $^\dagger$ total time}
\label{tab:large}
\centering\footnotesize\setlength{\tabcolsep}{2.9pt}
\begin{tabular}{lrrrrrrrrrrrrrrrrrr}
\toprule
& \multicolumn{3}{c}{NYC (990)} & \multicolumn{3}{c}{London (1874)} & \multicolumn{3}{c}{Berlin (1511)} & \multicolumn{3}{c}{Alameda (1734)} & \multicolumn{3}{c}{Building (1920)} & \multicolumn{3}{c}{Rubble (1657)}\\
\cmidrule(lr){2-4}\cmidrule(lr){5-7}\cmidrule(lr){8-10}\cmidrule(lr){11-13}\cmidrule(lr){14-16}\cmidrule(lr){17-19}
& $1^\circ$ & $5^\circ$ & time & $1^\circ$ & $5^\circ$ & time & $1^\circ$ & $5^\circ$ & time & $1^\circ$ & $5^\circ$ & time & $1^\circ$ & $5^\circ$ & time & $1^\circ$ & $5^\circ$ & time\\
\midrule
GLOMAP~\cite{glomap} & \textbf{95.6} & \textbf{99.1} & 543 & \textbf{94.2} & \textbf{98.8} & 785 & 82.4 & 88.6 & 1159 & \textbf{93.2} & \textbf{98.3} & 1161 & \multicolumn{3}{c}{no model} & 75.7 & 94.8 & 3110 \\
FastMap~\cite{fastmap} & 86.8 & 97.2 & 81.4 & 73.9 & 94.4 & 100 & 63.2 & 89.3 & 121 & 89.9 & 97.3 & 137 & 72.4 & 94.4 & 225 & 76.4 & 95.1 & 220 \\
InstantSfM~\cite{instantsfm} & 28.2 & 46.7 & 388 & 54.0 & 75.7 & 660 & \multicolumn{3}{c}{mem.} & \multicolumn{3}{c}{mem.} & \multicolumn{3}{c}{mem.} & \multicolumn{3}{c}{mem.} \\
VGGT-$\mu$~\cite{vggtmu} & 4.4 & 33.4 & 5.19 & 0.2 & 4.2 & \textbf{6.21} & 1.6 & 18.9 & \textbf{5.41} & 1.1 & 24.4 & \textbf{4.72} & 0.3 & 25.7 & \textbf{6.41} & 1.0 & 48.3 & 5.51 \\
VGGT-$\mu$ + refinement & 55.4 & 59.1 & 249$^\dagger$ & \multicolumn{3}{c}{mem.} & \multicolumn{3}{c}{mem.} & \multicolumn{3}{c}{mem.} & \multicolumn{3}{c}{mem.} & \multicolumn{3}{c}{mem.} \\
\midrule Ours, Fastest & 90.3 & 96.8 & \textbf{3.36} & 69.1 & 81.7 & 9.66 & \textbf{83.5} & \textbf{96.4} & 5.42 & 88.8 & 95.5 & 8.34 & 60.3 & 77.0 & 13.1 & \textbf{78.2} & \textbf{95.5} & \textbf{5.33} \\
Ours, Fine & 92.5 & 98.0 & 5.28 & 78.6 & 85.3 & 15.5 & 82.8 & 96.1 & 7.79 & 89.1 & 95.9 & 12.9 & \textbf{79.0} & \textbf{94.9} & 18.6 & 77.5 & 95.3 & 7.21 \\ 
\bottomrule
\end{tabular}
\end{table*}
Table~\ref{tab:large} gives the results on the four scenes of Zip-NeRF~\cite{zipnerf} and two aerial scenes of Mill-19~\cite{mill}, with the number of photos in parentheses. GLOMAP is the most accurate method on \emph{NYC}, \emph{London} and \emph{Alameda}. On \emph{Building} it returns no model: the view-graph calibration estimates a focal length 16 times too long. Our system is the most accurate on \emph{Berlin}, and on \emph{Rubble} the three methods are close. FastMap returns a nearly complete model for all six scenes. \emph{Fine} is ahead of it on \emph{NYC}, \emph{Berlin} and \emph{Building}, whereas on \emph{London} FastMap is clearly better at $5^\circ$, because \emph{Fine} leaves out \NFiLondonLost{} photos. \emph{Fastest} is not reliable at this size: on \emph{London} and \emph{Building} it is far behind \emph{Fine} and, at $5^\circ$, behind FastMap. The refinement of VGGT-$\mu$ exceeds the 24~GB of our GPU on five of the six scenes and InstantSfM on four. This concerns our hardware; the authors of InstantSfM used a GPU with 141~GB. Its memory use depends on the number of points and their observations rather than on the number of photos: \emph{London} has more photos than \emph{Berlin}, but InstantSfM starts from 259k points there and from 367k on \emph{Berlin}, and the models of GLOMAP contain 2.0 and 3.4 million observations. InstantSfM completes the former and fails on the latter. Where it succeeds, the solver of GLOMAP takes 9 to 52~min; that of FastMap takes 81 to 225~s. \emph{Fine} takes 5 to 19~s including features and matching. Once the photos are loaded, VGGT-$\mu$ without refinement takes 5 to 6~s, less than \emph{Fine} on all six scenes, but it recovers only a coarse camera layout, with an AUC of 0.2 to 4.4\,\% at $1^\circ$ and at most 48.3\,\% at $5^\circ$.

\ifweb
\subsection{Internet Photo Collections}
\label{sec:web}
\begin{table}[t]
\caption{Two internet collections of 1DSfM: run time (s), registered photos and AUC@$5^\circ$ (\%)}
\label{tab:web}
\centering\footnotesize\setlength{\tabcolsep}{2.8pt}
\begin{tabular}{lrrrrrrrr}
\toprule
& \multicolumn{4}{c}{Madrid Metropolis (1344)} & \multicolumn{4}{c}{Alamo (2915)}\\
\cmidrule(lr){2-5}\cmidrule(lr){6-9}
& solver & total & reg. & AUC & solver & total & reg. & AUC\\
\midrule
GLOMAP~\cite{glomap} & 200 & 775 & 610 & 36.4 & 882 & 1806 & 936 & 45.1 \\
FastMap~\cite{fastmap} & \multicolumn{4}{c}{failed} & \multicolumn{4}{c}{failed} \\
InstantSfM~\cite{instantsfm} & 90.4 & 665 & 528 & 30.0 & 198 & 1123 & 881 & 36.1 \\
VGGT-$\mu$~\cite{vggtmu} & 6.23 & 21.8 & 1344 & 23.2 & \multicolumn{4}{c}{out of memory} \\
\midrule Ours, Fastest & 3.45 & 3.91 & 482 & 29.9 & 11.1 & 12.5 & 819 & 32.1 \\
Ours, Fine & 7.24 & 7.70 & 540 & 32.7 & 20.9 & 22.2 & 900 & 39.3 \\ 
\bottomrule
\end{tabular}
\end{table}
To examine the run time on larger inputs we use two of the collections on which InstantSfM~\cite{instantsfm} reports its run time, with the same number of photos: \emph{Madrid Metropolis} (1344) and \emph{Alamo} (2915). Every photo has its own intrinsics, and many photos show something else or cannot be connected to the rest. The number of photos given to a program is therefore much larger than the number it reconstructs. No photo was removed by hand: InstantSfM and our system link two photos if at least 30 matches, and at least a quarter of all matches of the pair, agree with one relative pose, discard links that contradict the estimated rotations, and keep the largest connected group. For InstantSfM this group has 537 photos of \emph{Madrid Metropolis} and 892 of \emph{Alamo}. It starts from only 73k points on \emph{Alamo}, which therefore fits into the memory of our GPU while smaller sets of Sec.~\ref{sec:large} do not. Matching all pairs is impractical here; the database for the compared methods contains up to 4096 features per photo, matched to the 100 most similar photos found with a vocabulary tree. Table~\ref{tab:web} lists the time, the number of registered photos and the AUC at $5^\circ$ over the photos that have a reference pose (431 and 761); a photo with a reference pose that a method leaves out counts as wrong, and photos without one do not affect the AUC. This reference is itself an SfM result~\cite{onedsfm}. The refinement of VGGT-$\mu$ was not run on these collections. For orientation, the authors of InstantSfM report 223~s and 597~s for their system and 441~s and 1600~s for GLOMAP on a server GPU (NVIDIA H200).

GLOMAP is the most accurate method on both collections and registers the most photos among the methods that verify matches. \emph{Fine} reaches an accuracy similar to that of InstantSfM; its solver takes about a tenth of the time, and the total is lower by a larger factor because far fewer pairs are matched. All values are low compared with the other datasets. FastMap stops with an error on both collections: it estimates the lens distortion of one camera after the other and ends as soon as one of them has no usable image pair. In these databases, 22\,\% and 31\,\% of the photos have no verified match at all. VGGT-$\mu$ exceeds the GPU memory on \emph{Alamo}.
\fi

\subsection{View Synthesis}
\begin{table*}[t]
\caption{View synthesis, mean of 13 scenes}
\label{tab:nvs}
\centering\footnotesize
\begin{tabular}{lrrrrrrr}
\toprule
& PSNR (dB) & SSIM & LPIPS & cameras (s) & training (s) & total (s) & Gaussians (M)\\
\midrule
Reference poses + InstantGS~\cite{instantgs} & 27.18 & 0.841 & 0.215 & n/a & 0.84 & n/a & 1.28 \\
\midrule GLOMAP + InstantGS & 26.86 & 0.833 & 0.224 & 348 & 0.84 & 349 & 1.28 \\
FastMap + InstantGS & 24.21 & 0.768 & 0.307 & 254 & 0.67 & 255 & 0.94 \\
InstantSfM + InstantGS & 26.10 & 0.816 & 0.240 & 324 & 0.84 & 325 & 1.26 \\
VGGT-$\mu$ + InstantGS & 19.86 & 0.538 & 0.499 & 3.55 & 0.60 & 4.15 & 0.65 \\
VGGT-$\mu$ + ref.\ + InstantGS & 26.00 & 0.831 & 0.232 & 58.7 & 0.84 & 59.5 & 1.33 \\
\midrule Ours, Fastest & 26.87 & 0.827 & 0.233 & 0.36 & 0.59 & 0.95 & 1.18 \\
Ours, Fine & \textbf{27.41} & \textbf{0.844} & \textbf{0.210} & 0.59 & 1.22 & 1.81 & 1.20 \\ 
\bottomrule
\end{tabular}
\end{table*}
\begin{table*}[t]
\caption{PSNR (dB) of each scene}
\label{tab:scenes}
\centering\footnotesize\setlength{\tabcolsep}{4pt}
\begin{tabular}{lrrrrrrrrrrrrr}
\toprule
& bicycle & flowers & garden & stump & treehill & room & counter & kitchen & bonsai & train & truck & drjohnson & playroom\\
\midrule
Ref. + InstantGS & 25.2 & 22.0 & 27.1 & 27.1 & 23.3 & 31.0 & 28.5 & 30.9 & 30.7 & 21.7 & 25.4 & 29.5 & 30.8 \\
\midrule GLOMAP & 25.3 & 22.3 & 27.1 & 27.1 & 23.3 & 31.0 & 28.5 & 30.8 & 30.6 & 21.7 & 20.5 & 29.5 & 31.4 \\
FastMap & 23.5 & 20.8 & 25.3 & 24.9 & 22.7 & 28.7 & 26.1 & 26.3 & 29.3 & 19.6 & 23.1 & 19.7 & 24.6 \\
InstantSfM & 25.1 & 22.1 & 27.1 & 27.0 & 23.2 & 30.9 & 28.4 & 22.5 & 30.2 & 21.5 & 20.2 & 29.9 & 31.1 \\
VGGT-$\mu$ & 19.2 & 16.8 & 20.9 & 19.7 & 19.3 & 22.8 & 21.7 & 22.4 & 23.1 & 17.9 & 20.1 & 17.9 & 16.4 \\
VGGT-$\mu$ + ref. & 25.5 & 22.9 & 27.1 & 27.7 & 23.2 & 29.8 & 28.5 & 30.8 & 30.8 & 21.5 & 25.2 & 24.1 & 20.9 \\
\midrule Ours, Fastest & 24.9 & 21.8 & 26.9 & 26.9 & 23.2 & 30.6 & 28.2 & 30.5 & 30.2 & 21.2 & 24.9 & 29.3 & 30.7 \\
Ours, Fine & 25.5 & 22.4 & 27.3 & 27.2 & 23.2 & 31.2 & 28.9 & 31.3 & 31.3 & 22.0 & 25.5 & 29.6 & 30.8 \\ 
\bottomrule
\end{tabular}
\end{table*}
\IfFileExists{fig/views.jpg}{%
\begin{figure*}[t]
\centering\includegraphics[width=\linewidth]{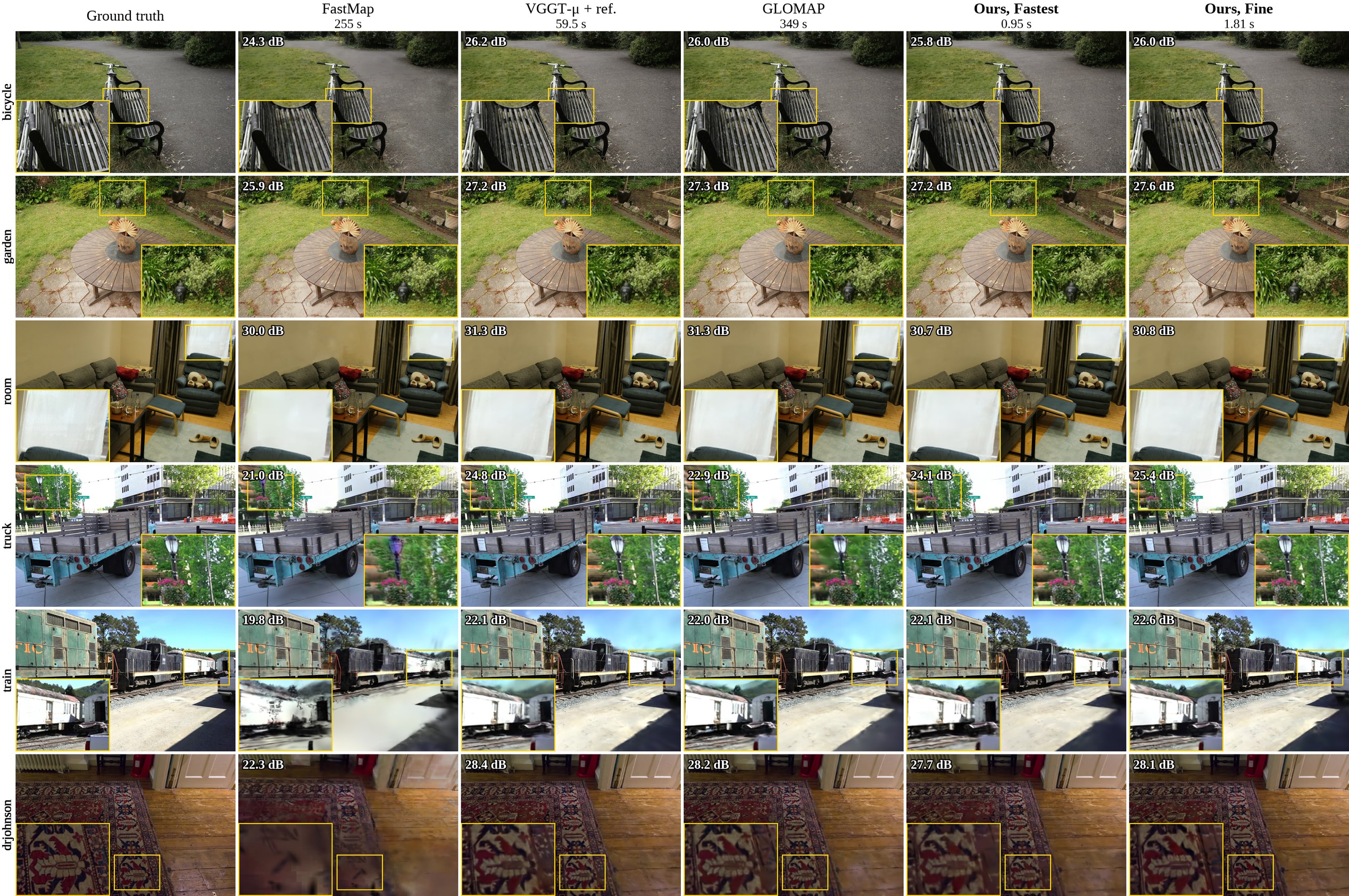}
\caption{Held-out views rendered after training with InstantGS on the cameras of each method, on scenes also shown in~\cite{gs3d}. Below each method: mean time from photo files to the trained model (Table~\ref{tab:nvs}). In the images: PSNR of the rendering. For each scene we show the held-out view with the median PSNR, averaged over the five methods; the enlarged region is the one in which the renderings differ most.}
\label{fig:views}
\end{figure*}}{}
For the compared methods, the reconstruction is exported, brought to a common scale and used by InstantGS with the settings of its authors. Every eighth photo is held out of the training; its pose is estimated together with the others, as is customary. We also train InstantGS on the reference poses that come with the datasets.

Table~\ref{tab:nvs} gives the averages and Table~\ref{tab:scenes} the single scenes. The time for the cameras runs from photo files to poses. \emph{Fastest} takes \NeeFastest{}~s from the photo files to the trained model, of which about a third is SfM. Its quality is that of the combination of GLOMAP and InstantGS, which takes several minutes, and 0.3~dB below InstantGS with reference poses. \emph{Fine} is above the latter. This does not mean that our poses are better than the reference: \emph{Fine} trains for 1500 instead of 1000 steps and starts from denser points. With the unmodified 1000-step schedule and sparse SfM points, i.e.\ with nothing changed but the cameras and points, our result is \NsameTrain{}~dB against \NrefTrain{}~dB with the reference. The cost of replacing the reference by our fast SfM is therefore about 0.15~dB.

The averages of the compared methods are influenced by a few failures. GLOMAP and InstantSfM place part of the photos of \emph{truck} wrongly, which we could reproduce with two further databases; InstantSfM also fails on \emph{kitchen}, and the refinement of VGGT-$\mu$ on the two indoor scenes of Deep Blending. On most other scenes, GLOMAP and refined VGGT-$\mu$ lead to the same or slightly better quality than our \emph{Fastest}. The predictions of VGGT-$\mu$ without refinement are not accurate enough for sharp models. FastMap reaches good pose accuracy at coarser thresholds but loses 1 to 5~dB against the reference on most scenes and more on Deep Blending.\IfFileExists{fig/views.jpg}{ Fig.~\ref{fig:views} shows examples.}{}

\subsection{Run Time and Ablation}
\label{sec:time}
\begin{table}[t]
\caption{Time of each SfM stage (ms)}
\label{tab:stages}
\centering\footnotesize
\begin{tabular}{lrr}
\toprule
Stage & \emph{Fastest} & \emph{Fine}\\
\midrule
SIFT & 76 & 76 \\
Pair selection & 20 & 20 \\
Matching & 51 & 268 \\
Focal length & 16 & 17 \\
Two-view geometry & 12 & 12 \\
Rotation averaging & 18 & 17 \\
Tracks & 1 & 1 \\
Positions & 29 & 29 \\
Bundle adjustment & 68 & 84 \\
\midrule Sum & 292 & 524 \\ 
\bottomrule
\end{tabular}
\end{table}
\begin{table}[t]
\caption{Ablation, one change to \emph{Fine} at a time: pose accuracy (AUC, \%) and SfM time}
\label{tab:ablation}
\centering\footnotesize\setlength{\tabcolsep}{3pt}
\begin{tabular}{lrrrrrr}
\toprule
& \multicolumn{3}{c}{Table~\ref{tab:scenes} scenes (13)} & \multicolumn{3}{c}{ETH3D, known (25)}\\
\cmidrule(lr){2-4}\cmidrule(lr){5-7}
& $1^\circ$ & $5^\circ$ & ms & $1^\circ$ & $5^\circ$ & ms\\
\midrule
\emph{Fine} & 89.8 & 97.8 & 501 & 82.2 & 93.2 & 177 \\ \midrule
$K_m=2048$ & 88.2 & 97.5 & 283 & 82.4 & 93.4 & 161 \\
$K=K_m=2048$ & 88.2 & 97.5 & 280 & 81.9 & 93.1 & 160 \\
$k=12$ partners & 88.4 & 97.4 & 395 & 82.3 & 93.4 & 166 \\
$k=48$ partners & 89.8 & 97.8 & 762 & 82.6 & 93.6 & 192 \\
all pairs & 90.3 & 97.9 & 2510 & 82.2 & 93.2 & 204 \\
joint positioning~\cite{glomap} & 88.7 & 97.2 & 558 & 79.4 & 91.3 & 184 \\
no baseline ratios & 89.7 & 97.8 & 489 & 82.3 & 93.3 & 162 \\
rotations free in all rounds & 88.1 & 97.5 & 501 & 82.2 & 93.2 & 175 \\
no rule for small sets & 89.9 & 97.9 & 503 & 80.2 & 92.3 & 132 \\
square pixels & 87.3 & 97.3 & 502 & 82.4 & 93.4 & 176 \\
free principal point & 78.7 & 95.5 & 521 & 81.2 & 93.0 & 178 \\
single BA round & 89.0 & 97.6 & 467 & 81.9 & 93.2 & 166 \\ 
\bottomrule
\end{tabular}
\end{table}
Table~\ref{tab:stages} lists the time of each stage, averaged over the nine scenes of Mip-NeRF~360, with the photos already in memory. The GPU is synchronized after every stage, which adds a little to the sum. No stage dominates in the setting \emph{Fastest}: feature extraction, pair selection with matching, and bundle adjustment take about a quarter of the time each. In \emph{Fine}, half of the time is spent on matching twice as many features.

Table~\ref{tab:ablation} examines the main choices. It gives the pose accuracy (AUC in \%) and the SfM time without decoding, as means of three runs per scene. The left columns are the 13 scenes that are also used for view synthesis (nine of Mip-NeRF~360, two of Tanks and Temples and two of Deep Blending), called view synthesis scenes below.
\emph{Pair selection:} matching all pairs with our own matcher takes five times as long in total and adds only half a point at $1^\circ$ on the view synthesis scenes. With only $k=12$ partners the accuracy drops by 1.4 points.
\emph{Positions:} replacing Eq.~(\ref{eq:lud}) by our implementation of the joint positioning of cameras and points used in~\cite{glomap}, from random initial values, is slower and less accurate, by 1.1 points at $1^\circ$ on the view synthesis scenes and by 2.8 on ETH3D. The baseline ratios of Eq.~(\ref{eq:ratio}) make no difference on these sets.
\emph{Rotations:} optimizing them from the first round of bundle adjustment on, with the stronger damping that this requires, costs 1.7 points on the view synthesis scenes.
\emph{Camera model:} the undistorted photos of the view synthesis scenes have slightly non-square pixels. Ignoring this costs 2.5 points at $1^\circ$. For ETH3D the intrinsics are known, so this row repeats \emph{Fine}; the difference of 0.2 points shows how much two sets of runs differ by chance. A free principal point is harmful on the view synthesis scenes, where the reference assumes it to be centered. On ETH3D with unknown intrinsics it is needed, because there it lies visibly off-center.
\emph{Number of features:} matching 2048 instead of 4096 features saves 40\,\% of the time and costs 1.6 points at $1^\circ$ on the view synthesis scenes. Detecting only 2048 as well makes no measurable difference. On ETH3D, whose sets are mostly small, the rule for small sets raises the number of features in these rows, too. Without this rule the accuracy there is 2 points lower.

The steps for difficult scenes are examined on Tanks and Temples (21 scenes, three runs each, AUC at $1^\circ$).
\emph{Loosely connected scenes:} without the steps of Sec.~\ref{sec:loose}, the mean of \emph{Fine} drops from 85.1 to 83.4\,\%. The loss comes from two scenes, \emph{Courthouse} (75 to 56\,\%) and \emph{Palace} (49 to 32\,\%; with these steps, one of three runs failed as well).
\emph{Lens distortion:} searching the focal length alone lowers the mean to 80.4\,\%, mainly on \emph{Palace}, \emph{Auditorium} and \emph{Ballroom}.
\emph{Baseline ratios:} with \emph{Fine} they again change nothing on average. With \emph{Fastest}, which has fewer matches, the mean is 83.6\,\% with and 82.1\,\% without them, because single runs on \emph{Ballroom}, \emph{Auditorium} and \emph{Temple} fail without them. On \emph{London}, \emph{Fastest} reaches 69\,\% with and 52\,\% without them, \emph{Fine} 79 and 58\,\%.

\begin{figure}[t]
\centering\includegraphics[width=\linewidth]{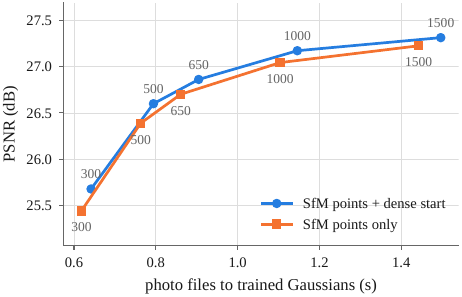}
\caption{Quality against total time from photo files to the trained model for different numbers of training steps (labels), with the SfM setting \emph{Fastest}. Mean of 13 scenes.}
\label{fig:schedule}
\end{figure}
Fig.~\ref{fig:schedule} shows the effect of the dense starting points and of the length of the schedule. The dense points cost 25 to 55~ms. They add about 0.2~dB when training is short and 0.1~dB when it is long. Below about 500 steps the quality drops quickly.

\section{LIMITATIONS}
\label{sec:limits}
\emph{Accuracy at the finest level.} We trade some accuracy for speed. GLOMAP keeps more tracks, detects SIFT features on upsampled photos and iterates bundle adjustment and triangulation; on all nine scenes of Mip-NeRF~360 and on \NGlWins{} of the 21 scenes of Tanks and Temples its poses are more precise than ours at the $1^\circ$ level.

\emph{Few and weakly overlapping photos.} Matches between coarse features become rare with wide baselines and little texture. In the ETH3D scene \emph{lounge}, four of ten photos are left out.

\emph{Look-alike structures.} If parts of a building look the same, a group of photos can be attached at the wrong place with consistent matches. The steps of Sec.~\ref{sec:loose} reduce this problem but do not solve it: in \emph{Palace} one group remains misplaced, and \emph{Courthouse} is clearly less accurate than with GLOMAP.

\emph{Variation between runs.} The results are not deterministic. On three quarters of the scenes, the best and the worst of five runs differ by less than two points at $1^\circ$. On a few they differ by more than ten: on \emph{meadow} and \emph{Courthouse}, and with \emph{Fastest} also on \emph{Temple} and \emph{London}.

\emph{Scaling.} Dense systems are the right choice up to about three thousand photos. The memory of the reduced camera system grows quadratically and its factorization cubically, so much larger collections would need a sparse or hierarchical solver. Accuracy is also less reliable on some large scenes. On \emph{London}, more than a hundred photos are left out, and \emph{Fastest} is much less accurate than \emph{Fine} on \emph{London} and \emph{Building} (Table~\ref{tab:large}).

\ifweb\emph{Internet photos.} Results on photo collections vary between runs, and repeated structures can lead to a wrong arrangement of parts of the scene.

\fi
\emph{Cameras.} Only the pinhole model with one radial term is implemented. Fisheye lenses and rolling shutter are not handled.

\emph{Batch processing.} The system processes a complete set of photos. It is not an online method and does not replace visual odometry or SLAM on a robot. The times refer to a running process; starting Python and creating the GPU context takes a few additional seconds once.

\section{CONCLUSION}
We have presented an SfM system that computes camera poses for a few hundred photos in a fraction of a second on a consumer GPU, and that, together with a fast Gaussian trainer, goes from photo files to a trained model in about one second. No step is new in principle. The gain comes from removing work that does not influence the result, above all most of the feature matching, and from formulating the remainder such that it fits the GPU. The accuracy is sufficient for view synthesis: with reference poses instead of ours, the same training gives nearly the same image quality. The code is available at \url{https://github.com/harryzhangzhx/FlashSfM}.


\begin{thebibliography}{10}
\bibitem{colmap} J.~L. Sch\"onberger and J.-M. Frahm, ``Structure-from-motion revisited,'' in \emph{Proc. IEEE Conf. Comput. Vis. Pattern Recognit. (CVPR)}, 2016, pp. 4104--4113.
\bibitem{glomap} L.~Pan, D.~Bar\'ath, M.~Pollefeys, and J.~L. Sch\"onberger, ``Global structure-from-motion revisited,'' in \emph{Proc. Eur. Conf. Comput. Vis. (ECCV)}, 2024.
\bibitem{gs3d} B.~Kerbl, G.~Kopanas, T.~Leimk\"uhler, and G.~Drettakis, ``3D Gaussian splatting for real-time radiance field rendering,'' \emph{ACM Trans. Graph.}, vol.~42, no.~4, 2023.
\bibitem{instantgs} J.~Kim and J.~Won, ``InstantGS: Redesigning 3D Gaussian splatting for subsecond training,'' \emph{arXiv:2612.29510}, 2026.
\bibitem{instantsfm} J.~Zhong \emph{et~al.}, ``InstantSfM: Towards GPU-native SfM for the deep learning era,'' \emph{arXiv:2510.13310}, 2025.
\bibitem{bae} Z.~Zhan, H.~Xu, Z.~Fang, X.~Wei, Y.~Hu, and C.~Wang, ``Bundle adjustment in the eager mode,'' \emph{IEEE Trans. Robot.}, 2026.
\bibitem{fastmap} J.~Li \emph{et~al.}, ``FastMap: Revisiting structure from motion through first-order optimization,'' in \emph{Proc. Int. Conf. 3D Vis. (3DV)}, 2026.
\bibitem{vggtmu} L.~Dill\'en \emph{et~al.}, ``VGGT-$\mu$: Lightweight relative pose regression at scale,'' \emph{arXiv:2611.36151}, 2026.
\bibitem{vggt} J.~Wang, M.~Chen, N.~Karaev, A.~Vedaldi, C.~Rupprecht, and D.~Novotny, ``VGGT: Visual geometry grounded transformer,'' in \emph{Proc. IEEE Conf. Comput. Vis. Pattern Recognit. (CVPR)}, 2025.
\bibitem{loopmap} L.~Pan \emph{et~al.}, ``Structure-from-motion by looping a feedforward transformer,'' \emph{arXiv:2612.10865}, 2026.
\bibitem{cusfm} J.~Yu \emph{et~al.}, ``CuSfM: CUDA-accelerated structure-from-motion,'' \emph{arXiv:2510.15271}, 2025.
\bibitem{wu} C.~Wu, ``Towards linear-time incremental structure from motion,'' in \emph{Proc. Int. Conf. 3D Vis. (3DV)}, 2013, pp. 127--134.
\bibitem{rome} S.~Agarwal, N.~Snavely, I.~Simon, S.~M. Seitz, and R.~Szeliski, ``Building Rome in a day,'' in \emph{Proc. IEEE Int. Conf. Comput. Vis. (ICCV)}, 2009, pp. 72--79.
\bibitem{sift} D.~G. Lowe, ``Distinctive image features from scale-invariant keypoints,'' \emph{Int. J. Comput. Vis.}, vol.~60, no.~2, pp. 91--110, 2004.
\bibitem{rootsift} R.~Arandjelovi\'c and A.~Zisserman, ``Three things everyone should know to improve object retrieval,'' in \emph{Proc. IEEE Conf. Comput. Vis. Pattern Recognit. (CVPR)}, 2012, pp. 2911--2918.
\bibitem{nister} D.~Nist\'er, ``An efficient solution to the five-point relative pose problem,'' \emph{IEEE Trans. Pattern Anal. Mach. Intell.}, vol.~26, no.~6, pp. 756--770, 2004.
\bibitem{l1irls} A.~Chatterjee and V.~M. Govindu, ``Efficient and robust large-scale rotation averaging,'' in \emph{Proc. IEEE Int. Conf. Comput. Vis. (ICCV)}, 2013, pp. 521--528.
\bibitem{lud} O.~\"Ozye\c{s}il and A.~Singer, ``Robust camera location estimation by convex programming,'' in \emph{Proc. IEEE Conf. Comput. Vis. Pattern Recognit. (CVPR)}, 2015, pp. 2674--2683.
\bibitem{onedsfm} K.~Wilson and N.~Snavely, ``Robust global translations with 1DSfM,'' in \emph{Proc. Eur. Conf. Comput. Vis. (ECCV)}, 2014, pp. 61--75.
\bibitem{edgs} D.~Kotovenko, O.~Grebenkova, and B.~Ommer, ``EDGS: Eliminating densification for efficient convergence of 3DGS,'' \emph{arXiv:2504.13204}, 2025.
\bibitem{fastgs} S.~Ren, T.~Wen, Y.~Fang, and B.~Lu, ``FastGS: Training 3D Gaussian splatting in 100 seconds,'' \emph{arXiv:2511.04283}, 2025.
\bibitem{sprintgs} R.~Watanabe and T.~Konno, ``SprintGS: Eliminating redundancy for fast 3D Gaussian splatting training,'' \emph{arXiv:2611.33796}, 2026.
\bibitem{onthefly} A.~Meuleman \emph{et~al.}, ``On-the-fly reconstruction for large-scale novel view synthesis from unposed images,'' \emph{ACM Trans. Graph.}, vol.~44, no.~4, 2025.
\bibitem{m360} J.~T. Barron, B.~Mildenhall, D.~Verbin, P.~P. Srinivasan, and P.~Hedman, ``Mip-NeRF 360: Unbounded anti-aliased neural radiance fields,'' in \emph{Proc. IEEE Conf. Comput. Vis. Pattern Recognit. (CVPR)}, 2022, pp. 5470--5479.
\bibitem{eth3d} T.~Sch\"ops \emph{et~al.}, ``A multi-view stereo benchmark with high-resolution images and multi-camera videos,'' in \emph{Proc. IEEE Conf. Comput. Vis. Pattern Recognit. (CVPR)}, 2017, pp. 3260--3269.
\bibitem{tnt} A.~Knapitsch, J.~Park, Q.-Y. Zhou, and V.~Koltun, ``Tanks and Temples: Benchmarking large-scale scene reconstruction,'' \emph{ACM Trans. Graph.}, vol.~36, no.~4, 2017.
\bibitem{db} P.~Hedman, J.~Philip, T.~Price, J.-M. Frahm, G.~Drettakis, and G.~Brostow, ``Deep blending for free-viewpoint image-based rendering,'' \emph{ACM Trans. Graph.}, vol.~37, no.~6, 2018.
\bibitem{zipnerf} J.~T. Barron, B.~Mildenhall, D.~Verbin, P.~P. Srinivasan, and P.~Hedman, ``Zip-NeRF: Anti-aliased grid-based neural radiance fields,'' in \emph{Proc. IEEE Int. Conf. Comput. Vis. (ICCV)}, 2023.
\bibitem{mill} H.~Turki, D.~Ramanan, and M.~Satyanarayanan, ``Mega-NeRF: Scalable construction of large-scale NeRFs for virtual fly-throughs,'' in \emph{Proc. IEEE Conf. Comput. Vis. Pattern Recognit. (CVPR)}, 2022.
\bibitem{keystone} S.~Aung, V.~Kocur, Y.~Ding, T.~Sattler, and Z.~Kukelova, ``Keystone: Proper refinement matters more than accurate SfM initialization,'' \emph{arXiv:2611.39121}, 2026.
\bibitem{loma} D.~Nordstr\"om \emph{et~al.}, ``LoMa: Local feature matching revisited,'' \emph{arXiv:2604.04931}, 2026.
\end{thebibliography}
\end{document}